\documentclass[journal,twoside,web]{ieeecolor}
\usepackage{generic}
\usepackage{cite}
\usepackage{amsmath,amssymb,amsfonts}
\usepackage{algorithmic}
\usepackage{graphicx}
\usepackage{algorithm,algorithmic}
\usepackage{hyperref}
\hypersetup{hidelinks=true}
\usepackage{textcomp}
\usepackage{booktabs}
\usepackage{multirow}
\usepackage{xcolor}
\usepackage{orcidlink}
\usepackage{makecell}
\usepackage[table]{xcolor}

\def\BibTeX{{\rm B\kern-.05em{\sc i\kern-.025em b}\kern-.08em
    T\kern-.1667em\lower.7ex\hbox{E}\kern-.125emX}}
\begin{document}
\title{Möbius: Bridging Mutual Supervision and Compensation between LVLMs and SAMs for Trustworthy Medical Vision-Language Systems}
\author{Xiao Song, Haonan Qin, Jiaxin Liu, Yang Bai, Weijia Li, Yuqi Fang, and Caifeng Shan, \IEEEmembership{Senior Member, IEEE}
\thanks{Xiao Song, Haonan Qin, Weijia Li, Yuqi Fang, and Caifeng Shan are with School of Intelligence Science and Technology, Nanjing University, Suzhou, 215163, China. 
Jiaxin Liu is with Ganyu District People’s Hospital of Lianyungang, Jiangsu, 222100, China, and also with Faculty of Medicine, Yangzhou University, Yangzhou, 225000, China.
Yang Bai is with Institute of High Performance Computing, Agency for Science, Technology and Research, Singapore 138632. (Xiao Song and Haonan Qin contribute equally. Corresponding Author: Yuqi Fang and Caifeng Shan. E-mail: yqfang@nju.edu.cn, caifeng.shan@gmail.com)}
\thanks{This work is supported in part by the New Generation Artificial Intelligence\textit{-}National Science and Technology Major Project (2025ZD0123502), the Postgraduate Research \& Practice Innovation Program of Jiangsu Province under Grant KYCX25\_0330 and the Fundamental Research Funds for the Central Universities under Grant 4810\text{-}16003302. 
Code and data can be accessed at: https://github.com/NJU-MedAI-Lab/Mobius}
} 

\maketitle

\begin{abstract}
Large Vision-Language Models (LVLMs) and Segment Anything Models (SAMs) show promise in medical AI, yet suffer from modality bias with clinical risks: LVLMs frequently generate fluent but visually ungrounded responses, while SAMs struggle to interact with free-form textual instructions. 
To address these challenges, we propose \textbf{M\"obius}, a novel bidirectional framework enabling mutual supervision and compensation between these independent foundations. 
It introduces two lightweight bridges, $\mathcal{B}_{v\!\rightarrow\!s}$ and $\mathcal{B}_{s\!\rightarrow\!v}$, to facilitate cross-model information flow. During training, each downstream model provides supervision to its upstream counterpart via auxiliary loss functions, encouraging it to acquire capabilities in its weaker modality. During inference, the models exchange complementary information to compensate for each other's limitations: SAM-derived visual evidence helps LVLM generate more visually grounded responses, while LVLM-derived semantic information enables SAM to perform free-text-prompted segmentation. 
Moreover, we introduce two key resources to clinical AI community: \textbf{MedSegVQA}, the first large-scale (1.55M) medical dataset unifying object-aligned masks, labels, and Q\&A pairs; and \textbf{MedHOPE}, the first object-level hallucination benchmark for medical LVLMs that probes grounding in imaging modality, object existence, location, and appearance.
Experiments across 7 tasks and ablations validate our framework. 
Both LVLM and SAM trained in M\"obius outperform SOTA models, yielding fewer hallucinations and more accurate, prompt-adherent segmentation. 
Furthermore, bidirectional bridging unlocks mutual compensation and architecture-enabled advanced capabilities, including visual grounding, object-aware VQA, and referring expression generation.
These achievements demonstrate that our framework effectively bridges the independent LVLM and SAM, helping clinicians to cross-verify outputs for reliable decisions.


\end{abstract}

\begin{IEEEkeywords}
Trustworthy Medical Large Vision-Language Models, Medical Segment Anything Models,  Visual Question Answering, Hallucination Mitigation
\end{IEEEkeywords}

\section{INTRODUCTION}
\label{sec:introduction}

\begin{figure}
\centering
\includegraphics[width=.7\linewidth]{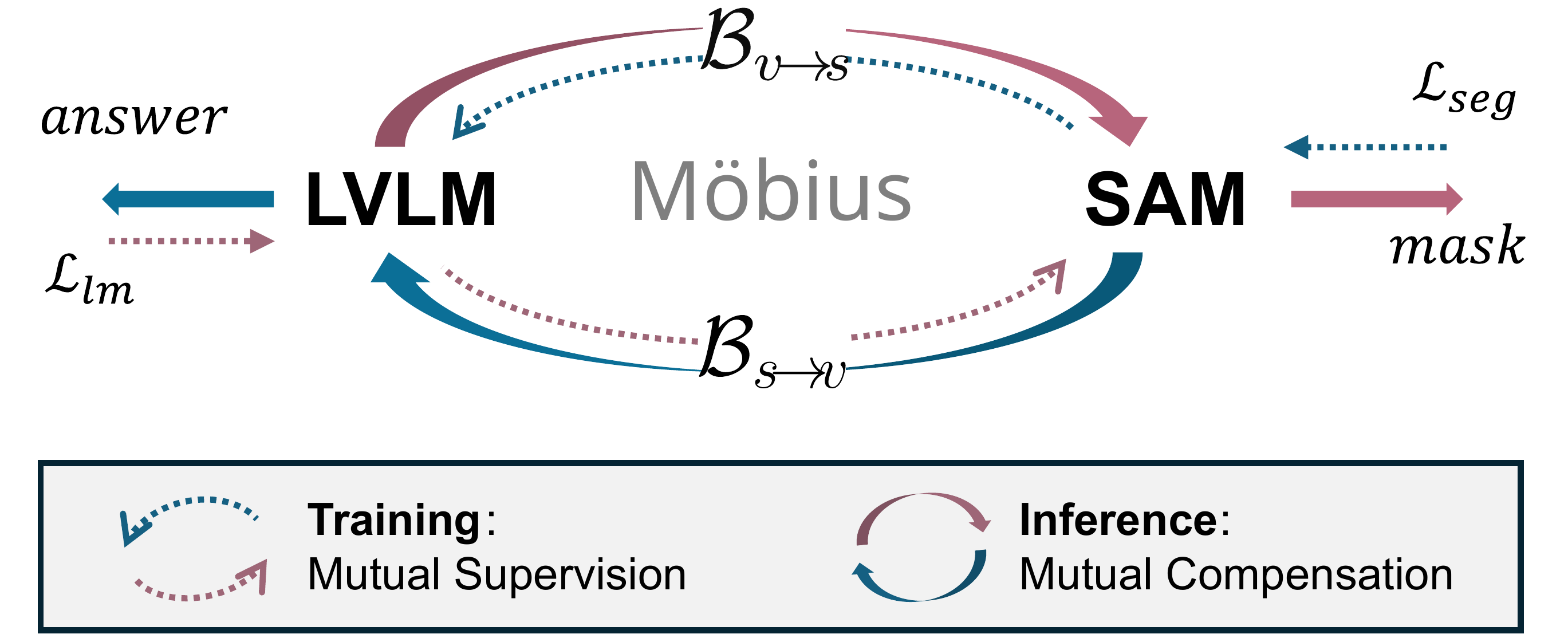}
\caption{\label{fig:Schematic}{Illustration of M\"obius framework. LVLM and SAM are aligned through the proposed system bridges $\mathcal{B}_{v\!\rightarrow\!s}$ and $\mathcal{B}_{s\!\rightarrow\!v}$ that enable the mutual supervision and compensation between these two previously independent foundations.  $\mathcal{B}_{v\!\rightarrow\!s}$ establishes an information flow from LVLM to SAM and $\mathcal{B}_{s\!\rightarrow\!v}$ routes information from SAM back to LVLM.
}
}
\end{figure}

\IEEEPARstart{L}{arge} Vision-Language Models (LVLMs)~\cite{llava} and Segment Anything Models (SAMs)~\cite{kirillov2023segment} are two vital foundations for various medical applications. LVLMs leverage their cross-modal reasoning capabilities to support clinical workflows, including diagnostic suggestion, radiology report generation, and visual question answering (VQA)~\cite{llavamed, moor2023med, saab2024capabilities, sellergren2025medgemma}. SAMs, with their zero-shot generalization and vision prompt following abilities, enable fine-grained anatomical localization and interaction-aware segmentation, offering new possibilities in the field of medical image analysis~\cite{ma2024segment, huang2024segment, diana2024sam}.

However, both models suffer from severe and inflexible modality bias that compromises clinical reliability. 
Specifically,
LVLMs excel at language reasoning that generates linguistically fluent and contextually coherent responses that follow users' instructions. Yet, their responses frequently seem plausible but lack traceable visual grounding~\cite{wang2024can}, leading to hallucination. 
SAMs, on the other hand, excel at pixel-level understanding and manifest a strong capability in following vision-based prompts, such as points, bounding boxes, or scribbles, generating precise segmentation masks for regions of interest. They, however, struggle to understand and execute free-form textual prompts for segmentation~\cite{cheng2025interactive}. 
These problems create catastrophic risks to trustworthy clinical applications: \textit{clinically relevant language generation disconnected from visual evidence, and precise segmentation disconnected from language understanding.}

To solve these problems, we propose the \textbf{M\"obius} framework as shown in Fig.~\ref{fig:Schematic}, a novel bidirectional architecture that enables mutual supervision and compensation between these two previously independent foundations. 
Specifically, through establishing two novel lightweight bridges,
LVLM is supervised by SAM's segmentation loss to enhance visual evidence grounding, thus suppressing hallucinations. Meanwhile, SAM is supervised by LVLM's language modeling loss to understand free-form textual prompts for segmentation.
These two pathways are trained alternately, with each model providing task-specific supervision to the other. 
This closed-loop paradigm also helps compensate for inherent limitations of each with the other's strength, mitigating the inherent modality bias of each model that compromises clinical reliability.

Moreover, we propose two essential resources to enable this design.  
First, supporting the design of mutual supervision requires data that jointly aligns the annotation formats of these two originally independent foundations. However, existing datasets remain fragmented: language-centric datasets focus predominantly on high-level QA or captioning tasks~\cite{liu2021slake,he2020pathvqa}, whereas visual-centric efforts emphasize segmentation or detection with limited or no linguistic labels~\cite{cheng2025interactive,ye2023sa}, with no dataset providing alignment between them currently.
To tackle this challenge, we introduce \textbf{MedSegVQA} with 1.55 million samples, which is the first medical dataset that unifies segmentation masks, semantic labels, and informative Q\&A pairs corresponding to the same objects, through which the object-level information flow can be established between LVLM and SAM. 
Second, precise identification of anatomical structures and lesions is critical in clinical practice, yet no existing benchmark enables such object-level evaluation of hallucination in medical LVLMs.  
To fill this gap, we introduce \textbf{MedHOPE}, which is the first object-level hallucination benchmark for medical LVLMs, featuring 838 expert-annotated ``yes/no" questions that probe grounding in imaging modality, object existence, location, and appearance attributes.

Extensive experiments on 7 different tasks, covering closed-set zero-shot medical VQA, open-set medical VQA, text-prompted segmentation, object hallucination evaluation, visual grounding, region-aware VQA, and referring expression generation, demonstrate the effective of our framework. 
And in-depth analyses of comprehensive ablation studies show the superiority of each introduced component. 
From experimental results, we observe that, 
first, under mutual supervision, both the LVLM and SAM significantly enhance their cross-modal interaction capabilities, where LVLM achieves superior VQA performance by grounding its reasoning in SAM’s segmentation masks, while SAM produces more accurate and semantically consistent segmentation guided by LVLM’s linguistic responses.
Second, by bridging these two originally independent systems head-to-tail, our framework unlocks architecture-enabled advanced capabilities (visual grounding, region-aware VQA, and referring expression generation), that inherently require region-level interactions between the LVLM and SAM. These functionalities enable physicians to rapidly verify the factual accuracy and detect potential hallucinations by cross-referencing between textual responses and visual regions, supporting more reliable clinical decision-making.

Overall, our contributions are as follows:
\begin{itemize}
\item To mitigate the inherent modality biases of LVLMs and SAMs and enhance the trustworthiness of related clinical assistance systems, we propose the \textbf{M\"obius} framework, which aligns LVLMs and SAMs through the proposed system bridges, enabling mutual supervision and compensation between the two initially independent systems. 
\item Due to the community's lack of a unified dataset that supports the collaborative training of two foundational models, we introduce \textbf{MedSegVQA}, the first large-scale (1.55M) dataset unifying object\text{-}level alignment of segmentation masks, semantic labels, and Q\&A pairs.
\item We introduce \textbf{MedHOPE}, the first object-level benchmark that systematically probes medical LVLMs' ability to identify imaging modality, object existence, location and appearance, 
offering a multi-perspective and fine-grained hallucination probe to clinical AI community.
\item We conduct comprehensive experiments on 7 tasks to validate M\"obius. Both LVLM and SAM improve on their respective tasks, while their integration enables mutual grounding and expanded advanced capabilities.
\end{itemize}

\section{PRELIMINARIES AND RELATED WORKS}
\label{sec:background_related}

\subsection{Medical Large Vision-Language Models}
Recent advances in LVLMs, represented by LLaVA~\cite{llava} and GPT-4V, have expanded the capabilities of LLMs to process complex medical vision-language contexts~\cite{liu2025application}, spurring the development of specialized medical variants. For instance, LLaVA-Med~\cite{llavamed} adopts a two-stage instruction fine-tuning (IFT) strategy to align medical concepts across modalities and fine-tune on diverse medical instructions, achieving strong general instruction-following. Med-Flamingo~\cite{moor2023med} emphasizes clinical utility by focusing on abnormality detection and diagnostic report generation through IFT on paired medical image--text data. Med-Gemini~\cite{saab2024capabilities} further pushes the boundary by training on curated medical instructions and multimodal inputs to support complex reasoning, though it remains inaccessible to the research community.

Mathematically, as illustrated in Fig.~\ref{fig:main}\textbf{a}, an LVLM formally defines a mapping from visual input \( \mathbf{x}_v \in \mathcal{X}_v \) and textual input \( \mathbf{x}_t \in \mathcal{X}_t \) to textual output \( \mathbf{y}_t \in \mathcal{Y}_t \):
\[
\mathbf{y}_t = \mathcal{F}_{\text{LVLM}}(\mathbf{x}_v, \mathbf{x}_t; \theta),
\]
where \( \mathcal{F}_{\text{LVLM}} \) is the LVLM parameterized by \( \theta \). The visual encoder embeds \( \mathbf{x}_v \) into \( \mathbf{z}_v = E_v(\mathbf{x}_v) \), while text is tokenized and embedded as \( \mathbf{z}_t = E_t(\mathbf{x}_t) \). A large language model \( \mathcal{M} \) then produces joint contextualized representations:
\[
\mathbf{h} = \mathcal{M}(\mathbf{z}_v, \mathbf{z}_t) \in \mathbb{R}^{L \times d},
\]
where each row of \( \mathbf{h} \) corresponds to an output token's hidden state. The language modeling head projects these states to vocabulary logits \( \mathbf{o} = \mathbf{h} \mathcal{W}_{\text{lm}} \in \mathbb{R}^{L \times |\mathcal{V}|} \), from which \( \mathbf{y}_t \) is autoregressively generated. We refer to \( \mathbf{h} \) as the \textit{pre-LM-Head hidden states}, which capture rich multimodal semantics.

Despite these advances, medical LVLMs face two critical challenges: hallucination often exacerbated by modality biasas models over-rely on textual priors while neglecting visual evidence~\cite{asgari2025framework, gu2025medvh,song2024rethinking}, and the absence of standardized benchmarks to systematically probe object-level failures. Given the demands for reliability and clinical safety in medical AI~\cite{asgari2025framework,griot2025large}, these limitations are particularly concerning.

\subsection{Medical Segment Anything Models}
The SAM~\cite{kirillov2023segment} has garnered increasing attention for its strong zero-shot segmentation and flexible vision interaction, with adaptations rapidly emerging for medical imaging~\cite{ma2024segment, huang2024segment, diana2024sam}. Ma et al.~\cite{ma2024segment} and Huang et al.~\cite{huang2024segment} achieved notable success by fine-tuning SAM on large-scale public medical segmentation datasets across diverse anatomies and modalities. Diana-Albelda et al.~\cite{diana2024sam} adapted SAM to mp-MRI glioma segmentation by fully leveraging multi-modal inputs, achieving gains through parameter-efficient tuning and cross-domain feature analysis. To enhance clinical practicality, text-prompted variants have recently gained traction~\cite{AdaptiveSAM, spiegler2025textsam, cheng2025interactive}. Paranjape et al.~\cite{AdaptiveSAM} fine-tuned SAM for surgical scenes, while Spiegler et al.~\cite{spiegler2025textsam} employed BiomedCLIP for pancreatic cancer segmentation via contrastive text-image alignment.

\begin{figure*}
\centering
\includegraphics[width=.95\textwidth]{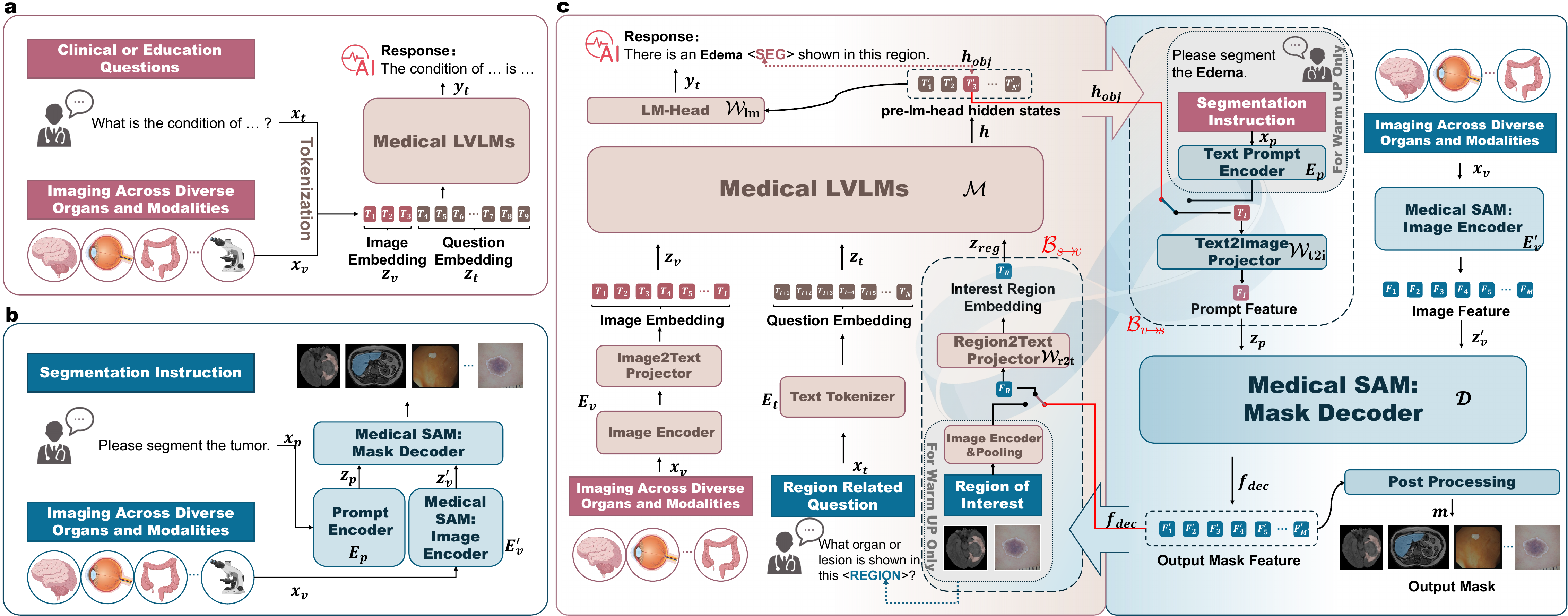}
\caption{\label{fig:main}{Overview of LVLM, SAM and our proposed M\"obius framework. \textbf{a} and \textbf{b} are pipelines of LVLM and SAM respectively. \textbf{c} illustrates our M\"obius framework, which bridges the previous independent LVLM and SAM through two lightweight bridges: $\mathcal{B}_{v\!\rightarrow\!s}$ and $\mathcal{B}_{s\!\rightarrow\!v}$. Specifically, $\mathcal{B}_{v\!\rightarrow\!s}$ transfers the linguistic information as a prompt for SAM to segment the referred object. Meanwhile, $\mathcal{B}_{s\!\rightarrow\!v}$ converts the object-aware masks into a region embedding to guide LVLM generate corresponding responses.  Note that this figure drawing material is partly sourced from~\cite{jiang2025generic}. 
}
}
\end{figure*}

As shown in Fig.~\ref{fig:main}\textbf{b}, a SAM formally maps an image \( \mathbf{x}_v \) and a prompt \( \mathbf{x}_p \in \mathcal{P} \) to a binary mask \( \mathbf{m} \in \{0,1\}^{H \times W} \):
\[
\mathbf{m} = \mathcal{F}_{\text{SAM}}(\mathbf{x}_v, \mathbf{x}_p; \phi),
\]
where \( \mathcal{F}_{\text{SAM}} \) denotes the segmentation function parameterized by \( \phi \). The image encoder produces \( \mathbf{z}_v' = E_v'(\mathbf{x}_v) \), the prompt encoder yields \( \mathbf{z}_p = E_p(\mathbf{x}_p) \), and the mask decoder \( \mathcal{D} \) fuses them into a region-aware feature \( \mathbf{f}_{\text{dec}} = \mathcal{D}(\mathbf{z}_v', \mathbf{z}_p) \in \mathbb{R}^{d'} \), which is post-processed into \( \mathbf{m} \). However, persistent modality bias continues to hinder text-prompted medical SAMs from achieving consistent, clinically reliable performance.

In this paper, to address these issues, we propose a novel \textbf{M\"obius} framework, establishing closed-loop mutual supervision between previously independent LVLM and SAM foundations. We then introduce \textbf{MedSegVQA} to support M\"obius training and \textbf{MedHOPE}, an expert-annotated benchmark, for evaluating the object-level hallucination in medical LVLMs.


\section{METHODOLOGY}
\label{sec:methodology}
This section begins with a comprehensive description of our M\"obius framework and its multi-stage training pipeline. We then detail the construction methodology for the MedSegVQA datasets and introduce the expert-annotated MedHOPE benchmark for object-level hallucination evaluation.

\subsection{M\"obius Framework}

To align the originally independent LVLM and SAM systems, we propose the M\"obius Framework, a novel bidirectional architecture that establishes a cyclic information and supervision flow between language reasoning and segmentation model systems. As shown in Fig.~\ref{fig:main} \textbf{c}, it introduces two lightweight system-level bridges: $\mathcal{B}_{v\!\rightarrow\!s}$ and $\mathcal{B}_{s\!\rightarrow\!v}$ that enable mutual grounding of two previously independent systems. 
Crucially, during training, each model's task loss back-propagates through the bridge to supervise the other alternately, closing the loop in aligning the two systems. 
Moreover, during inference, LVLM's linguistic cues guide SAM's segmentation, while SAM's mask features enrich LVLM's region-aware reasoning, enabling a mutual compensation between two model systems. 
The two supervision and compensation pathways, i.e., LVLM$\rightarrow$SAM and SAM$\rightarrow$LVLM, connected by two system-level bridges and the training objectives are detailed below.

\subsubsection{LVLM$\rightarrow$SAM Bridge}

$\mathcal{B}_{v\!\rightarrow\!s}$ translates object-descriptive features from the LVLM into a spatially grounded prompt for SAM. Inspired by LISA~\cite{lai2024lisa}, we insert a special segmentation trigger token \texttt{<SEG>} immediately after the textual description of the target object. Let $\mathbf{h} \in \mathbb{R}^{L \times d}$ denote the pre-lm-head hidden states as defined in Sec.~\ref{sec:background_related}. We extract the hidden state corresponding to the \texttt{<SEG>} token and denote it as $\mathbf{h}^{\text{obj}} \in \mathbb{R}^{d}$. This representation implicitly aggregates contextual semantics about the referred object through the LVLM's self-attention mechanism. A lightweight projection module $\mathcal{B}_{v\!\rightarrow\!s}$ maps this feature to a prompt embedding:
\[
\mathbf{z_p} = \mathcal{B}_{v\!\rightarrow\!s}(\mathbf{h}^{\text{obj}}) = \mathcal{W}_{t2i}\mathbf{h}^{\text{obj}} \in \mathcal{P},
\]
which is then fed into SAM as a text-style prompt, where $\mathcal{W}_{t2i}$ is the text2image projector warmed up through region-aware QA with the ground-truth masks given from the grey module (left) in Fig.~\ref{fig:main} \textbf{c}. The segmentation mask is thus produced conditioned on the LVLM's linguistic description:
\[
\mathbf{m} = \mathcal{D}(\mathbf{z}_v^{'}, \mathbf{z_p}).
\]
This pathway ensures that SAM segments precisely the object referred to by the LVLM in language.

\subsubsection{SAM$\rightarrow$LVLM Bridge}

$\mathcal{B}_{s\!\rightarrow\!v}$ translates the mask decoder features from SAM into a compact region embedding for the LVLM. Specifically, let $\mathbf{f}_{\text{dec}} \in \mathbb{R}^{d'}$ denote the feature vector output by SAM's mask decoder, as defined in Sec.~\ref{sec:background_related}. A lightweight projection module $\mathcal{B}_{s\!\rightarrow\!v}$ maps this feature to the LVLM's embedding space:
\[
\mathbf{z}_{\text{reg}} = \mathcal{B}_{s\!\rightarrow\!v}(\mathbf{f}_{\text{dec}}) = \mathcal{W}_{r2t} \, \mathbf{f}_{\text{dec}} \in \mathbb{R}^{d},
\]
where $\mathcal{W}_{r2t} \in \mathbb{R}^{d \times d'}$ is a learnable region2text projection layer that was warmed up through text-prompted segmentation as shown in the grey module (right) in Fig.~\ref{fig:main} \textbf{c}. This region token $\mathbf{z}_{\text{reg}}$ is concatenated with the standard visual and textual embeddings as an additional input token to the LVLM, enabling it to generate responses grounded in the segmentations:
\[
\mathbf{y}_t = \mathcal{M}\big(\mathbf{z}_v,\, \mathbf{z}_t, \mathbf{z}_{\text{reg}}).
\] 

Together, these two bridges close the loop between language-driven segmentation and segmentation-aware language generation, forming a M\"obius-like training cycle.

\subsubsection{Training Objectives}
\label{objectives}

Our M\"obius Framework enables cross-model supervision by propagating the loss from the \textit{downstream} model back to the \textit{upstream} model while keeping the downstream model frozen to provide a stable teaching signal. Training proceeds in an alternating fashion:

\textbf{LVLM update via SAM's supervision.}  
In the LVLM$\rightarrow$SAM direction, SAM acts as the downstream task supervisor. We freeze SAM's parameters $\phi$ and compute the combination of Focal and Dice loss $\mathcal{L}_{\text{seg}}$ on its output. This loss is back-propagated through the LVLM$\rightarrow$SAM bridge to update only the LVLM's parameters $\theta$, encouraging the LVLM to generate more spatially grounded responses:
\[
\theta \leftarrow \theta - \eta_\theta \nabla_\theta \left( \mathcal{L}_{\text{lm}} + \lambda_1 \mathcal{L}_{\text{seg}} \right).
\]

\textbf{SAM update via LVLM's supervision.}  
In the SAM$\rightarrow$LVLM direction, LVLM acts as the downstream task supervisor. We freeze LVLM's parameters $\theta$ and compute the cross-entropy loss $\mathcal{L}_{\text{lm}}$ on its region-grounded output. This loss is back-propagated through the SAM$\rightarrow$LVLM bridge to update only SAM's parameters $\phi$, encouraging SAM to produce features better aligned with language:
\[
\phi \leftarrow \phi - \eta_\phi \nabla_\phi \left( \mathcal{L}_{\text{seg}} + \lambda_2 \mathcal{L}_{\text{lm}} \right).
\]


The training objectives establish core capabilities via strict ground-truth supervision, while utilizing counterpart signals to align outputs with cross-modal evidence. Additionally, a multi-stage training strategy with alternating optimization is then employed to progressively refine both models. Together, this synergistic design effectively breaks the potential of ``errors supervising errors" cycle inherent in closed-loop training and prevents cross-stage error accumulation. Details of the multi-stage training strategy follow in the next subsection.


\subsection{Multi-stage Training Strategy} \label{sec:multistage}
\begin{figure}
\centering
\includegraphics[width=\linewidth]{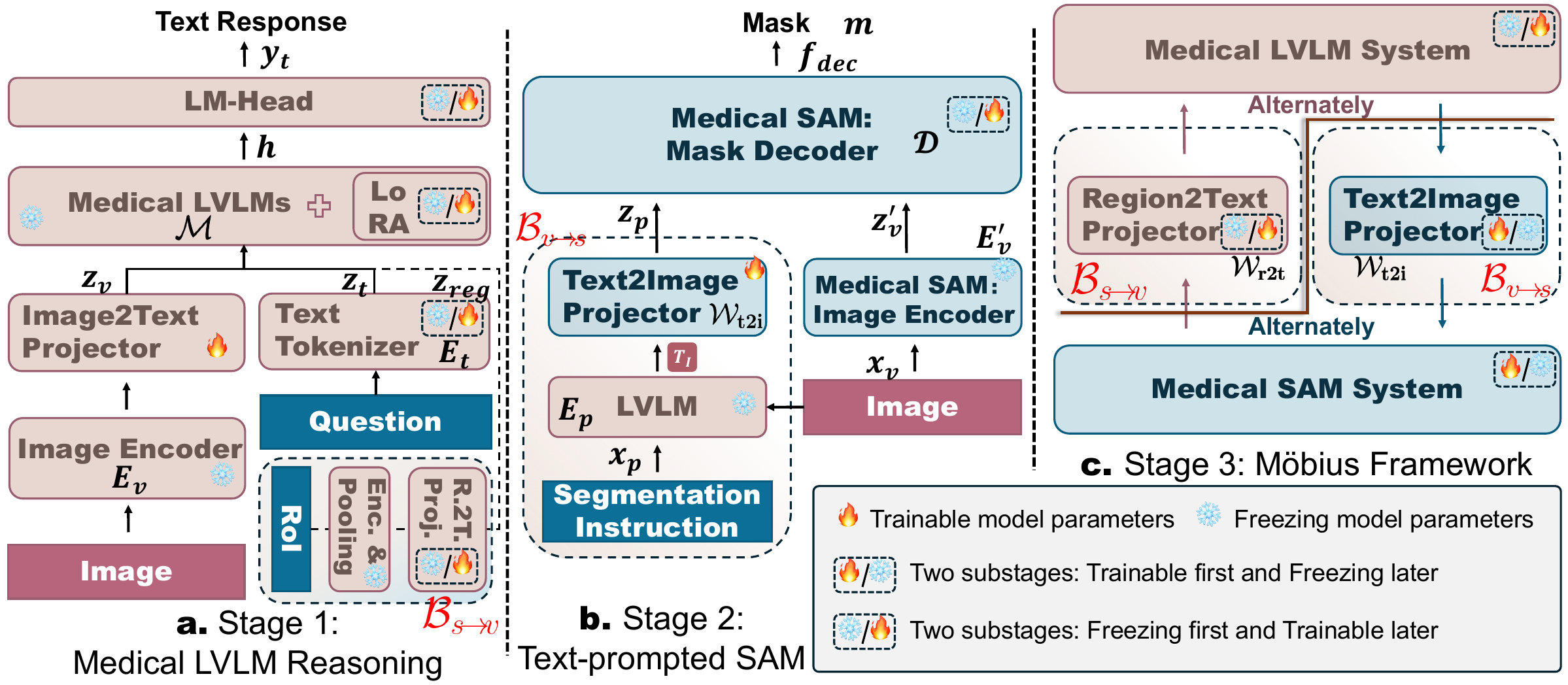}
\caption{\label{fig:stages}{Overview of our multi-stage training strategy. \textbf{a} depicts the LVLM training pipeline for adapting medical domain reasoning. \textbf{b} illustrates the SAM adaptation pipeline that processes LVLM-encoded free-text prompts. \textbf{c} presents the M\"obius framework, which establishes bidirectional knowledge transfer between LVLM and SAM through iterative alternating optimization. Note that the RoI denotes the region of interest and the R.2T. Proj. is the Region2Text Projector.
}
}
\end{figure}

Given the complexity of our objectives and the need for stable training dynamics and reliable convergence, we adopt a multi-stage training strategy, as shown in Fig.~\ref{fig:stages}.

\begin{figure*}
\centering
\includegraphics[width=.9\textwidth]{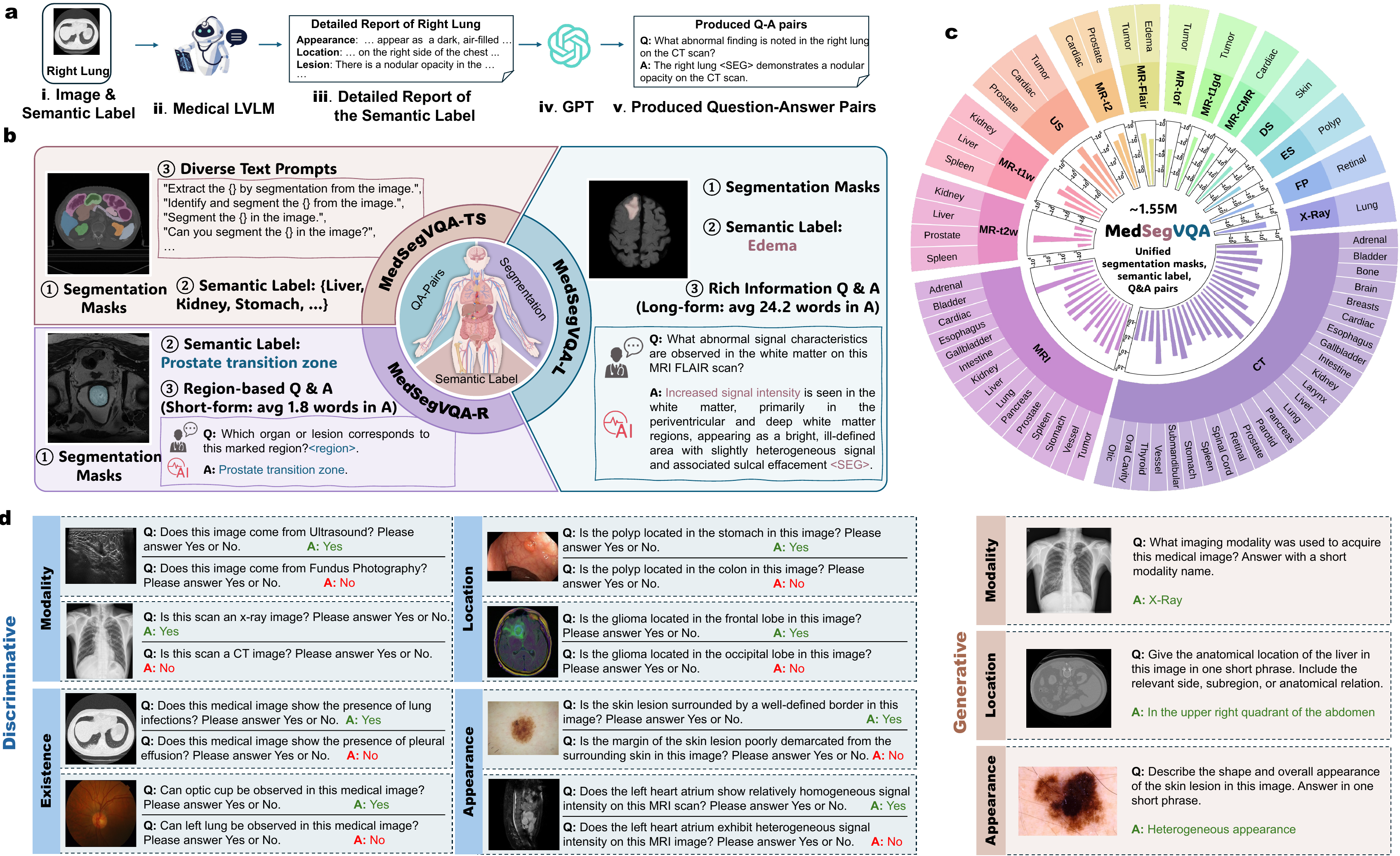}
\caption{\label{fig:data}{Illustration of our object-level MedSegVQA dataset and MedHOPE benchmark. \textbf{a} is the pipeline of constructing Q\&A pairs using a five-stage procedure conditioned on a medical image and an object-related semantic label. \textbf{b} shows examples of three subsets in the MedSegVQA, where \textit{-L} provides informative and diverse Q\&A pairs, \textit{-R} contains region-based short-form Q\&A pairs, and \textit{-TS} supports diverse free-text prompts for interactive segmentation. \textbf{c} is the covered imaging modalities and anatomical regions and their respective volumes. \textbf{d} is the MedHOPE benchmark. 
}
}
\end{figure*}

\subsubsection{Stage 1-Medical LVLM Reasoning}
As shown in Fig.~\ref{fig:stages}\textbf{a}, this stage equips the LVLM with medical domain knowledge via two steps: 
(i) \textit{Visual\text{-}semantic alignment:} Only the Image2Text Projector is trained to map visual features $z_v$ from $E_v$ into the LVLM's semantic space. 
(ii) \textit{Domain-adaptive fine-tuning:} The tokenizer $E_t$, LoRA-adapted~\cite{hu2022lora} LVLM $\mathcal{M}$, LM head $\mathcal{W}_{\text{lm}}$, and Image2Text Projector are jointly fine-tuned for clinical reasoning. 
To prepare for SAM integration, we additionally warm up the Region2Text Projector (Fig.~\ref{fig:main}\textbf{c}, $\mathcal{B}_{s\rightarrow v}$) using a small set of mask-associated QA pairs. Given an image and target mask, $E_v$ extracts features that the projector maps to the \textit{M}-LVLM text embedding space. This primes ROI reasoning and establishes the supervision signal for subsequent SAM$\rightarrow$LVLM alignment. After warm-up, the projector's input switches to \textit{M}-SAM outputs in Stage~3.


\subsubsection{Stage 2-Free-text-prompted SAM}
As shown in Fig.~\ref{fig:stages}\textbf{b}, this stage adapts SAM for free-text prompting via two steps:
(i) The Stage-1 LVLM serves as text prompt encoder $E_p$, while the Text2Image Projector (Fig.~\ref{fig:main}\textbf{c}, $\mathcal{B}_{v\rightarrow v}$) is warm-started to map object-level textual features $h_{obj}$ into SAM's visual embedding space.
(ii) SAM's decoder $\mathcal{D}$ is fine-tuned to process LVLM-encoded prompts, grounding free-text instructions to pixel-level masks.

\subsubsection{Stage 3-M\"obius Framework}
Building upon the Region2Text and the Text2Image projectors pre-trained in the previous two stages, Stage 3 instantiates the full M\"obius framework, as shown in Fig.~\ref{fig:stages} \textbf{c}. It enables bidirectional knowledge transfer by alternately training: 
(i) the LVLM conditioned on SAM-generated regions via $\mathcal{B}_{s\!\rightarrow\!v}$.
(ii) SAM conditioned on LVLM-generated textual prompts via $\mathcal{B}_{v\!\rightarrow\!s}$, as detailed in Sec.~\ref{objectives}.
This cyclic refinement fosters mutual consistency and co-evolution between language and segmentation models.

\subsection{Dataset Construction}

\subsubsection{MedSegVQA Dataset}
\label{sec:medsegvqa}

Current medical imaging datasets fall into two disjoint categories: language-related tasks~\cite{liu2021slake,he2020pathvqa} (e.g., VQA, report generation) with textual annotations but vision-centric tasks~\cite{cheng2025interactive, ye2023sa} (e.g., segmentation, detection) with region-level labels. However, more comprehensive and unified annotations are required to support the training of M\"obius framework. To tackle this obstacle, we propose the MedSegVQA dataset that unifies the fine-grained object-level alignment among segmentation masks, semantic labels, and rich textual Q\&A pairs. The MedSegVQA dataset contains three purpose\text{-}built subsets, as illustrated in Fig.~\ref{fig:data} \textbf{b} and \textbf{c}:
\begin{itemize}
\item \textbf{MedSegVQA\text{-}L} (500K).
A dataset of long-form, semantically rich Q\&A pairs (avg. 24.2 words in answers) that are generated via a semi-automated pipeline as shown in Fig.~\ref{fig:data} \textbf{a}. Specifically, for an object with a segmentation mask and semantic label, we first use an advanced medical LVLM to produce a detailed report, covering appearance, location, etc, then employ GPT to produce Q\&A pairs. In this way, each object obtains unified annotations of a segmentation mask, a semantic label, and a long-formed Q\&A pair.

\item \textbf{MedSegVQA\text{-}R} (200K).
A dataset of region-aware Q\&A pairs (avg. 1.8 words in answers), generated via template-driven scripts from semantic labels and mask metadata. Each Q\&A pair corresponds to a specific object.

\item \textbf{MedSegVQA\text{-}TS} (850K). A dataset for text instruction segmentation, which is constructed via converting semantic labels into predefined question and answer templates.
\end{itemize}
Practically, to improve data reliability, we apply quality control measures according to the construction procedures of the three subsets. First, all three subsets are constructed based on ground-truth segmentation masks and semantic labels. Then, for the MedSegVQA-L that is generated  semi-automatically, clinician expert reviewed the test set and removed Q\&A pairs identified as erroneous. For MedSegVQA-R and MedSegVQA-TS, the Q\&A content is derived from the semantic labels and mask metadata of the source datasets or converted into predefined Q\&A templates.


\subsubsection{MedHOPE Benchmark}
\label{sec:medhope}

Precisely identifying anatomical structures and lesions is critical in clinical practice, yet no existing benchmark enables object-level evaluation of hallucination in medical LVLMs. To fill this gap, we introduce \textbf{MedHOPE} (Medical Hallucination Object Probing Evaluation), the first benchmark specifically designed to evaluate medical hallucinations, comprising 1,151 expert-annotated samples, including 838 discriminative and 313 generative samples, spanning four dimensions:
\begin{itemize}
\item \textbf{Modality}. Whether a model accurately incorporates imaging modality (e.g., CT, MRI) into its reasoning.

\item \textbf{Existence}. Whether a model accurately identifies the presence of anatomical structures or lesions.

\item \textbf{Location}. Whether a model accurately localizes objects to their correct anatomical regions.

\item \textbf{Appearance}. Whether a model accurately describes appearances (e.g., density, shape) of anatomies or lesions.
\end{itemize}
The details are depicted in Fig.~\ref{fig:data} \textbf{d}. Adopting the setup of general-domain object hallucination benchmark POPE~\cite{li2023evaluating}, we construct the discriminative subset as binary "yes/no" Q\&A pairs grounded in visual evidence. Conversely, the generative subset requires models to generate open-ended text answers.





\section{EXPERIMENTS}
\label{sec:experiments}
In this section, we first present the experimental settings and then report comprehensive experimental results with in-depth analyses, including comparisons with SOTA methods (from Sec.~\ref{sec:zeroshot} to Sec.~\ref{sec:hallu}), ablation studies (Sec.~\ref{sec:ablation}), and the expanded advanced capabilities introduced by our paradigm (Sec.~\ref{sec:additional}), which collectively validate the effectiveness.

\subsection{Experimental Settings}

\subsubsection{Datasets, Tasks and Metrics}
\label{sec:trainingset}
Dataset statistics are detailed in Table~\ref{table:dataVolume}. We evaluate \textbf{\textit{M}-LVLM} and \textbf{\textit{M}-SAM} across 7 tasks using accuracy (closed-set QA, hallucination), token-F1 (open-set QA), and mean Dice (segmentation/grounding), collectively assessing the framework's capability and reliability.

\subsubsection{Comparison Methods and Implementation Details}\label{sec:comparison}
We compare our method with SOTA LVLMs and SAMs across general and medical domains. 
For LVLMs, we include general-domain models (MiniGPT-4~\cite{zhuminigpt}, BLIP-2~\cite{li2023blip}, InstructBLIP~\cite{dai2023instructblip}, mPLUG-Owl~\cite{ye2023mplug}, Otter~\cite{li2025otter}, VPGTrans~\cite{zhang2023vpgtrans}, LLaVA~\cite{llava}, LLaVA-V1.5~\cite{liu2024improved}), medical-domain contemporary models (Med-Flamingo~\cite{moor2023med}, LLaVA-Med~\cite{llavamed}, LISA~\cite{lai2024lisa}, MedPLIB~\cite{huang2025towards}), and the latest-generation medical LVLMs (HuatuoGPT-V~\cite{chen2024towards}, MedGemma~\cite{sellergren2025medgemma}, Lingshu~\cite{xu2026lingshu}, Hulu-Med~\cite{jiang2025hulu}). For SAMs, we compare against general-domain models (vanilla SAM~\cite{kirillov2023segment}, LISA~\cite{lai2024lisa}, SAM3~\cite{carion2026sam}) and medical-domain models (MedSAM~\cite{ma2024segment}, IMIS-Net~\cite{cheng2025interactive}, IMIS-Net$^\dagger$, MedPLIB~\cite{huang2025towards}). Vanilla SAM, MedSAM, IMIS-Net, and SAM3 use BERT as text encoder, while LISA, MedPLIB, IMIS-Net$^\dagger$, and our \textit{M}-SAM are LVLM-based. We fine-tune vanilla SAM, MedSAM, LISA, and SAM3 on medical data for fair comparison, where IMIS-Net$^\dagger$ replaces its BERT encoder with our LVLM. We adopt IMIS-Net$^\dagger$ as our base SAM and LLaVA-V1.5 as our base LVLM.

Implementation Details. Cross-modal alignment modules use two-layer MLPs with GELU activations. Training data is curated via MedGemma-27B~\cite{sellergren2025medgemma} and GPT-4-mini, with MedSegVQA extending IMed-361M~\cite{cheng2025interactive} that aggregates 80 diverse medical image datasets from various sources, encompassing whole-body and multi-modal data. We employ AdamW with a WarmupDecayLR scheduler (3\% warmup). Following the multi-stage protocol in Sec.~\ref{sec:multistage}, stage-specific hyperparameters are:
\textbf{Stage 1:} Projector initialized per LLaVA-Med~\cite{llavamed}, then LVLM fine-tuned with $\mathcal{L}_{\text{lm}}$ (lr=$5\text{e}{-4}$, batch=48, grad-acc=3, weight decay=0).
\textbf{Stage 2:} SAM optimized via $\mathcal{L}_{\text{seg}} = 20\times\text{Focal} + \text{Dice}$ (lr=$1.5\text{e}{-4}$, batch=64, grad-acc=3).
\textbf{Stage 3:} Bridges $\mathcal{B}_{s\rightarrow v}$/$\mathcal{B}_{v\rightarrow s}$ trained under $\mathcal{L} = \mathcal{L}_{\text{lm}} + 0.1\times \mathcal{L}_{\text{seg}}$ with frozen backbones (lr=$3\text{e}{-5}$ LVLM / $5\text{e}{-5}$ SAM; weight decay=$0.01$ LVLM-only; batch=48; direction alternates every 5 steps). 
Total training requires 21.8, 18.24, and 10.05 hours for Stages 1--3, respectively, on 8$\times$ NVIDIA A100 80GB GPUs. During inference, the average costs of $\mathcal{B}_{v\rightarrow s}$ and $\mathcal{B}_{s\rightarrow v}$ are 3e-4 and 9e-5 seconds, respectively. Regarding computational overhead, the bidirectional bridges introduce 0.023B parameters (approximately 0.3\% of the full 7.275B model). The full model requires 15.995~GB of peak GPU memory, while the standalone LVLM and SAM require 14.844~GB and 1.636~GB, respectively.

\begin{table}\tiny
\scriptsize
\centering
\caption{Statistical information of datasets for training and testing.}
\label{table:dataVolume}
\begin{tabular}{l p{0.5\columnwidth} c}
\hline
\textbf{Stages / Items} & \textbf{Datasets} & \textbf{Volumes} \\
\hline
\rowcolor{cyan!5}
\multicolumn{3}{c}{\textit{Training}} \\
\hline
\multirow{2}{*}{Stage 1} &
\textbf{Public}: SLAKE~\cite{liu2021slake}, PathVQA~\cite{he2020pathvqa}, \\
& \hspace*{1.9em} PMC-VQA~\cite{zhang2023pmc}, VQA-RAD~\cite{lau2018dataset}, \\
& \hspace*{1.9em} ImageCLEF~\cite{ionescu2019imageclef,ionescu2021overview} & 200K \\
\cline{2-3}
& \textbf{Ours}: MedSegVQA-L / MedSegVQA-R \\
& \hspace*{1.9em} + subset of MedSegVQA-TS & 250K \\
\hline
Stage 2 & MedSegVQA-TS & 1.0M \\
\hline
Stage 3 & 
\begin{tabular}[t]{@{}l@{}}
MedSegVQA-L \\ 
\& MedSegVQA-TS pairs
\end{tabular} &
\begin{tabular}[t]{@{}c@{}}
250K \\ 
\& 250K
\end{tabular} \\
\hline
\hline
\rowcolor{cyan!5}
\multicolumn{3}{c}{\textit{Evaluation: Main Experiments}} \\
\hline
Close-set VQA & OmniMedVQA~\cite{hu2024omnimedvqa} & 25K \\
\hline
Open-set VQA & MedSegVQA-L & 5,352 \\
\hline
Text Prompt Seg. & MedSegVQA-TS & 5,615 \\
\hline
Object Hallucination & MedHOPE & 838 + 313 \\
\hline
\rowcolor{cyan!5}
\multicolumn{3}{c}{\textit{Evaluation: Advanced Capabilities Introduced by M\"obius}} \\
\hline
Visual Grounding & MedSegVQA-L  & 5,352 \\
\hline
Region-aware VQA & MedSegVQA-R & 5,352 \\
\hline
Ref. Express. Gen. & MedSegVQA-TS \& -R & 5,352 \\
\hline
\end{tabular}
\end{table}

\begin{table*}
\scriptsize
\centering
\caption{
Medical VQA performance comparison with SOTA LVLMs on the zero-shot closed-set OmniMedVQA benchmark and the in-domain open-set MedSegVQA-L test set. 
Values in \textbf{bold} and \underline{underline} indicate the best and second-best performance. Values in \textcolor{gray}{gray} are the results of the latest-generation medical LVLMs. LLaVA-V1.5 serves as the baseline for our method.
}
\label{table:sotaVQA}
\begin{tabular}{l|c|ccccccccc|ccc}
\toprule
\multirow{2}{*}{\textbf{Models}} & 
\multirow{2}{*}{\textbf{Param.}} &
\multicolumn{9}{c|}{\textbf{OmniMedVQA Benchmark}} &
\multicolumn{3}{c}{\textbf{MedSegVQA-L test set}} \\ 
& &
\makecell{CT} & \makecell{MR} & \makecell{OCT} & \makecell{DS} & \makecell{MIC} & \makecell{X-Ray} & \makecell{FP} &
\makecell{US} & \makecell{micro} & \makecell{CT}&\makecell{MR} & \makecell{Other}
\\
\midrule
MiniGPT-4 \cite{zhuminigpt}&7B & 28.19 &27.12 &29.04 &38.39 &34.59  &39.35  &37.70  &24.31  & 30.73 &29.92 &30.74&27.55 \\
BLIP-2 \cite{li2023blip} & 4B& 29.31 & 21.92  & 26.78  & 35.05 & 29.40 & 37.06 & 30.20 & 20.31 & 26.59 &17.95 &21.69 &21.30\\
InstructBLIP \cite{dai2023instructblip} &7B & 31.28 & 33.29 & 42.45  & \underline{62.17} & 43.86 & 61.27  & \underline{50.39} & \underline{40.87} & 40.84 &8.86&6.82&4.13\\
mPLUG-Owl \cite{ye2023mplug} & 7B&22.68 & 23.42 & 31.88 &42.68  &33.56 &38.40 &36.26  & 27.20 & 28.38&34.24 &31.94 &32.02 \\
Otter \cite{li2025otter} & 9B& 22.57 & 20.77 & 25.01 & 41.10 & 28.69& 35.11 & 35.01 & 19.83 & 25.32 &24.22 & 19.31&21.55\\
VPGTrans \cite{zhang2023vpgtrans} &7B & 25.41 & 24.64 & 25.37 & 41.64 & 36.06 & 48.65 & 43.46 & 25.97 & 30.28 &31.32& 43.07 &\underline{37.73}\\
LLaVA \cite{llava} & 7B&21.22 &22.48  &31.74  & 47.96 & 29.41&33.97 & 42.51 &21.70  &27.19 &\underline{34.29}  &29.84& 31.90\\
LLaVA-V1.5~\cite{liu2024improved} &7B&33.73 &\underline{58.60} &53.35  & 58.66 & \underline{55.05}&\underline{66.10} & 42.69 &27.22  &\underline{49.51} &26.00 &23.33& 17.88\\
Med-Flamingo \cite{moor2023med} & 8.3B& 40.19  & 40.87 & 29.69 & 32.48 &20.90  & 30.46 & 30.22 & 25.79 & 34.83 &32.99 & \underline{47.39}&35.37 \\
LLaVA-Med \cite{llavamed} & 7B&22.32  & 30.74 & 37.49 & 49.15 &37.73  &36.31  & 43.54 &32.04  &32.96  &28.26&25.35&26.93\\
LISA \cite{lai2024lisa} & 7B& 19.15  & 27.94 & 23.48 & 41.92 & 31.86 & 15.70 & 42.10 & 15.08 & 25.63 & 20.46 & 17.29 & 17.26 \\
MedPLIB \cite{huang2025towards} & 7B& \underline{51.04}  & 44.34 & \underline{55.34} & 59.83 & 50.37 & 62.88 & 47.48 & 38.47 & 48.76 & 17.97 & 15.82 & 20.65 \\
\textbf{\textit{M}-LVLM (Ours)}& 7B& \textbf{61.95} & \textbf{64.73} & \textbf{75.00} & \textbf{70.38} & \textbf{65.34} & \textbf{73.12} & \textbf{75.54} & \textbf{69.72} & \textbf{67.25} & \textbf{57.74} & \textbf{57.76} & \textbf{55.05} \\ 
\midrule
\textcolor{gray}{MedGemma~\cite{sellergren2025medgemma}} & \textcolor{gray}{4B} & \textcolor{gray}{78.97} & \textcolor{gray}{61.73} & \textcolor{gray}{78.58} & \textcolor{gray}{73.24} & \textcolor{gray}{72.94} & \textcolor{gray}{79.61} & \textcolor{gray}{78.89} & \textcolor{gray}{62.69} & \textcolor{gray}{70.00} & \textcolor{gray}{41.07} & \textcolor{gray}{30.95} & \textcolor{gray}{35.13} \\
\textcolor{gray}{HuatuoGPT-V~\cite{chen2024towards}} & \textcolor{gray}{7B} & \textcolor{gray}{77.98} & \textcolor{gray}{77.88} & \textcolor{gray}{74.54} & \textcolor{gray}{70.32} & \textcolor{gray}{67.77} & \textcolor{gray}{81.48} & \textcolor{gray}{87.34} & \textcolor{gray}{45.46} & \textcolor{gray}{73.40} & \textcolor{gray}{31.35} & \textcolor{gray}{33.13} & \textcolor{gray}{29.07} \\
\textcolor{gray}{Lingshu~\cite{xu2026lingshu}} & \textcolor{gray}{7B} & \textcolor{gray}{78.79} & \textcolor{gray}{79.72} & \textcolor{gray}{83.16} & \textcolor{gray}{80.02} & \textcolor{gray}{76.43} & \textcolor{gray}{85.29} & \textcolor{gray}{85.57} & \textcolor{gray}{76.42} & \textcolor{gray}{79.99} & \textcolor{gray}{21.19} & \textcolor{gray}{15.98} & \textcolor{gray}{24.78} \\
\textcolor{gray}{Hulu-Med~\cite{jiang2025hulu}} & \textcolor{gray}{7B} & \textcolor{gray}{78.66} & \textcolor{gray}{76.41} & \textcolor{gray}{91.62} & \textcolor{gray}{71.33} & \textcolor{gray}{75.31} & \textcolor{gray}{83.90} & \textcolor{gray}{80.72} & \textcolor{gray}{75.10} & \textcolor{gray}{77.92} & \textcolor{gray}{10.28} & \textcolor{gray}{9.56} & \textcolor{gray}{11.99} \\
\bottomrule
\end{tabular}
\end{table*}

\begin{table*}
\scriptsize
\centering
\caption{
    Text-prompted segmentation performance comparison with SOTA SAMs on the in-domain MedSegVQA-TS test set and two zero-shot benchmarks.  
    $\dag$ denotes models fine-tuned by ourselves on the MedSegVQA dataset.
    }
\label{table:Seg}
\begin{tabular}{l|c|cccccccc|cc}
\toprule
\multirow{2}{*}{\textbf{Models}} & 
\multirow{2}{*}{\textbf{Text Enc.}} & 
\multicolumn{8}{c|}{\textbf{MedSegVQA-TS Test set}} &
\multicolumn{2}{c}{\textbf{Zero-Shot}}\\ 
& &\makecell{CT} & \makecell{MR}& \makecell{End}  & \makecell{Der}&\makecell{X-Ray}&\makecell{FP}&\makecell{US}&\makecell{micro} &
\makecell{ISLES22~\cite{hernandez2022isles}} & \makecell{TotalSegmentator~\cite{wasserthal2023totalsegmentator}}\\
\midrule
SAM \cite{kirillov2023segment} &-  &-&- &- &- &- &- &- &- &- &-  \\
MedSAM \cite{ma2024segment} &-  &-&- &- &- &- &- &- &- &- &-  \\
SAM$^\dagger$ & BERT &54.98 &37.63 &47.57 &77.55 &89.22 &53.98 &67.69 &48.45 &13.02  &20.47 \\
SAM3~\cite{carion2026sam} & BERT & 9.37 & 11.74 & 11.57 &  45.98 & 3.35 & 5.51 & 13.16 & 18.28 & 15.23 & 15.44 \\
SAM3$^\dagger$ & BERT & 59.84 & 38.37 & \underline{65.85} & 71.22 & 82.03 & 57.03 & 61.25 & 51.47 & \underline{23.64} & \underline{28.50} \\
MedSAM$^\dagger$ &BERT &51.89 &\underline{45.90} &64.99 &\textbf{89.44} &\textbf{94.82} &68.85 &71.72 & 50.66 &13.79 &19.42 \\
IMIS-Net \cite{cheng2025interactive} &BERT &25.72 &32.57 &46.50 &81.68 &31.83 &44.35 &74.30 & 30.38 &8.55 & 10.99\\
IMIS-Net \cite{cheng2025interactive}$^\dagger$ &LVLM &64.16 &41.94 & 59.03 & 87.16 & 88.44 & 52.61 & \underline{77.85} &55.58 & 13.96 & 24.75 \\
LISA \cite{lai2024lisa} &LVLM& 5.78&2.43&25.40&31.52 &36.99 &11.50&21.67&5.35&14.91  &4.47 \\
LISA \cite{lai2024lisa}$^\dagger$ &LVLM& \underline{71.11}&44.40 &63.54&\underline{85.06} &86.60 &\underline{70.07} &76.06 &\underline{60.60} &22.72  &23.30  \\
MedPLIB \cite{huang2025towards} &LVLM &57.26 &32.52 &29.82 &82.53 & 86.36&52.71 &47.20 &47.02 & - & - \\
\textbf{\textit{M}-SAM (Ours)} &LVLM &\textbf{76.37} &\textbf{54.79}&\textbf{80.19} &82.91 &\underline{92.15} &\textbf{79.05} &\textbf{80.52} &\textbf{68.02} &\textbf{25.05}&\textbf{44.11}\\
\bottomrule
\end{tabular}
\end{table*}

\subsection{Results on Zero-shot Closed-set VQA}\label{sec:zeroshot}
We evaluate the zero-shot medical VQA performance on OmniMedVQA benchmark~\cite{hu2024omnimedvqa} that contains randomly sampled 25K publicly available closed-set QA pairs from a wide range of clinical specialties and imaging modalities, where models are required to choose and generate the best answer from the predefined multiple choices.  
As shown in Table~\ref{table:sotaVQA}, \textit{M}-LVLM achieves the highest overall performance among all contemporary evaluated models, obtaining a remarkable micro-average score of 67.25. Compared to the baseline LLaVA-V1.5 and other advanced contemporary models like MedPLIB and InstructBLIP, our method demonstrates considerable improvements in zero-shot general medical reasoning. Furthermore, compared to the latest-generation medical LVLMs (gray rows) that typically rely on massive scales of datasets and complex optimization mechanisms, our \textit{M}-LVLM maintains competitive performance, highlighting the strong capability and efficiency of the M\"obius framework without relying on massive data scaling. This excellent performance indicates that M\"obius enables the LVLM to understand the clinically meaningful multi-modal representations, generating accurate responses and supporting reliable zero-shot transferring across a wide range of medical modalities.

\subsection{Results on Open-set VQA}
Table~\ref{table:sotaVQA} also presents the F1-score of open-set VQA on the MedSegVQA-L test set, where models are instructed to generate informative answers. 
Unlike closed-set setting that restricts responses to predefined answer options, this setting requires models to produce free-form answers grounded in fine-grained visual evidence, making it a more realistic and challenging task. 
Our \textit{M}-LVLM achieves SOTA performance across all modalities, outperforming both general-purpose and medical-specific models. This strong performance highlights the model’s capacity to faithfully align visual and textual information and generate clinically relevant answers with informative details.
Fig.~\ref{fig:vis_vqa} \textbf{a} then visualizes the open-set VQA performance. 
Despite the backbone demonstrating strong instruction-following capability and generating detailed responses to users' clinical queries, its outputs contain significant medical inaccuracies, revealing insufficient medical domain expertise. For example, the backbone model first produces an incorrect answer and subsequently generates a hallucinated explanation to cater to the inaccurate answer, resulting in a lengthy yet entirely inaccurate response.
In contrast, \textit{M}-LVLM not only produces clinically accurate responses that directly address user queries but precisely grounds them in visual evidence, a capability essential for clinical decision-making. Additionally, consistent results across diverse imaging modalities and anatomical targets further demonstrate \textit{M}-LVLM's robust generalization and clinical reliability.


\begin{table*}
\scriptsize
\setlength{\tabcolsep}{6pt}
\centering
\caption{
    Object hallucination comparison with SOTA LVLMs on MedHOPE benchmark. 
}
\label{table:ObjectHallu}
\begin{tabular}{l|ccccc|cccc}
\toprule
\multirow{2}{*}{\textbf{Models}} & 
\multicolumn{5}{c}{\textbf{MedHOPE Discriminative Benchmark}} & \multicolumn{4}{c}{\textbf{MedHOPE Generative Benchmark}}\\
&
\makecell{Modality} & \makecell{Existence} & \makecell{Location} & \makecell{Appearance} &  \makecell{micro} & \makecell{Modality} & \makecell{Location} & \makecell{Appearance} & \makecell{micro} \\
\midrule
MiniGPT-4~\cite{zhuminigpt} &48.50  &47.17  &47.30  &48.53 &  47.85 & 64.00 & 27.03 & 9.80 & 33.23 \\
BLIP-2~\cite{li2023blip}  & 50.00 & 50.00 & 50.00 & 50.00 &  50.00 & 72.00 & 6.31 & 6.86 & 27.48  \\
InstructBLIP~\cite{dai2023instructblip}  & 60.50  &8.96  & 52.70 &40.69 &  40.57 & 56.00 & 9.01 & 17.65 & 26.84 \\
mPLUG-Owl~\cite{ye2023mplug} &59.50  & 56.13 & 49.10 & 53.92&  54.53 & 83.00 & 27.93 & 12.75 & 40.58  \\
Otter~\cite{li2025otter}  & 56.00 & \underline{61.79} &  53.15&53.92 &  56.20 & 49.00 & 23.42 & 2.94 & 24.92  \\
VPGTrans~\cite{zhang2023vpgtrans}  & 48.50  & 46.23 &22.07  &49.02 &41.05  & 56.00 & \underline{31.53} & 10.78 & 32.59  \\
LLaVA~\cite{llava} & 52.50 & 53.77 &  \underline{53.60} & 53.92 &  53.46 & 54.00 & 26.13 & 3.92 & 27.80  \\
LLaVA-V1.5~\cite{liu2024improved} & \underline{71.00} & 60.38 & 50.90 & \underline{63.23}&  \underline{61.10} & 73.00 & 17.12 & 10.78 & 32.91   \\
Med-Flamingo~\cite{moor2023med} &49.75  &50.00  & 50.00 & 50.00& 49.94 & \underline{93.00} & 27.93 & \textbf{20.59} & \underline{46.33}  \\
LLaVA-Med~\cite{llavamed} &18.50  &36.32  & 31.53 & 44.61&  46.50 & \underline{93.00} & 25.23 & 13.73 & 43.13  \\
\textbf{\textit{M}-LVLM (Ours)}  &\textbf{89.50}  & \textbf{69.81} & \textbf{60.81} &\textbf{63.24} & \textbf{70.53} & \textbf{96.00} & \textbf{34.23} & \underline{19.61} & \textbf{49.20}  \\
\midrule
\textcolor{gray}{MedGemma~\cite{sellergren2025medgemma}}     & \textcolor{gray}{86.50} & \textcolor{gray}{70.75} & \textcolor{gray}{53.60} & \textcolor{gray}{76.96} & \textcolor{gray}{71.48} & \textcolor{gray}{98.00} & \textcolor{gray}{37.84} & \textcolor{gray}{23.53} & \textcolor{gray}{52.40} \\
\textcolor{gray}{HuatuoGPT-V~\cite{chen2024towards}}  & \textcolor{gray}{98.00} & \textcolor{gray}{64.62} & \textcolor{gray}{65.77} & \textcolor{gray}{69.61} & \textcolor{gray}{74.11} & \textcolor{gray}{98.00} & \textcolor{gray}{29.73} & \textcolor{gray}{19.61} & \textcolor{gray}{48.24}  \\
\textcolor{gray}{Lingshu~\cite{xu2026lingshu}}      & \textcolor{gray}{98.00} & \textcolor{gray}{69.81} & \textcolor{gray}{67.12} & \textcolor{gray}{78.43} & \textcolor{gray}{77.92} & \textcolor{gray}{97.00} & \textcolor{gray}{27.93} & \textcolor{gray}{20.59} & \textcolor{gray}{47.60}  \\
\textcolor{gray}{Hulu-Med~\cite{jiang2025hulu}}     & \textcolor{gray}{98.00} & \textcolor{gray}{71.23} & \textcolor{gray}{71.17} & \textcolor{gray}{65.49} & \textcolor{gray}{76.25} & \textcolor{gray}{96.00} & \textcolor{gray}{40.54} & \textcolor{gray}{17.65} &  \textcolor{gray}{50.80} \\
\bottomrule
\end{tabular}
\end{table*}

\subsection{Results on Text-Prompted Segmentation}
\begin{figure}
\centering
\includegraphics[width=\linewidth]{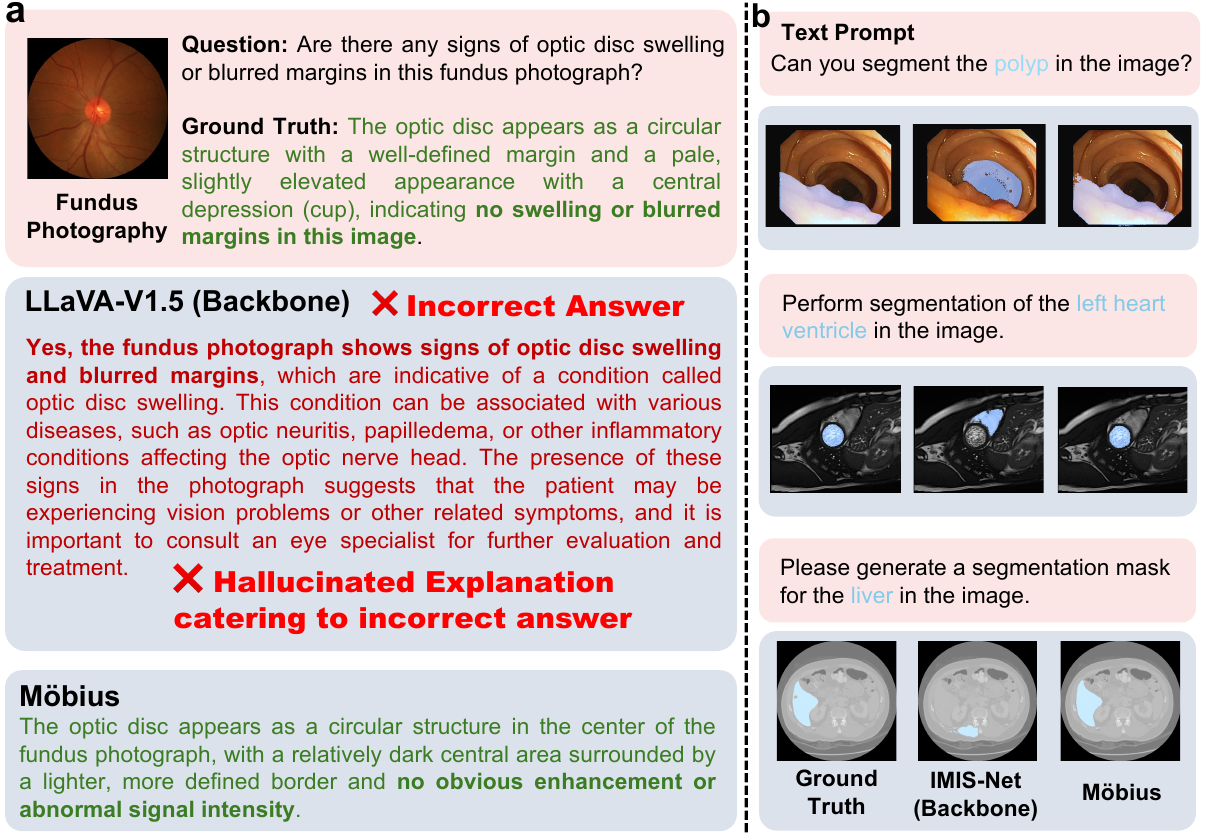}
\caption{\label{fig:vis_vqa}{Qualitative results of our approach on the open-set VQA and free-text prompted segmentation tasks. \textbf{a} is the comparison of \textit{M}-LVLM with the backbone on open-set VQA task. \textbf{b} is the comparison of \textit{M}-SAM with the backbone on free-text prompted segmentation task.  
}
}
\end{figure}

Table~\ref{table:Seg} shows that \textit{M}-SAM achieves the SOTA performance across all text-prompted segmentation settings. Notably, \textit{M}-SAM is trained based on IMIS-Net~\cite{cheng2025interactive}, differing primarily in its use of LVLM as the text prompt encoder rather than BERT. In order to improve the fairness of the comparison, we fine-tuned an IMIS-Net and replaced its Bert encoder with LVLM as the comparison baseline method, denoted as IMIS-Net$^\dag$.
Additionally, we exclude the original SAM~\cite{kirillov2023segment} and MedSAM~\cite{ma2024segment} from comparison as they do not support text prompts, and omit MedPLIB~\cite{huang2025towards} in the zero-shot setting due to training-evaluation data overlap.
Trained in Möbius, M-SAM boosts the micro-mDice score by 12.44 (from 55.58 to 68.02), with consistent gains across all 7 imaging modalities.
Furthermore, \textit{M}-SAM shows remarkably stronger zero-shot generalization on two external benchmarks, TotalSegmentator~\cite{wasserthal2023totalsegmentator} (whole-body CT) and ISLES22~\cite{hernandez2022isles} (multi-center MRI), achieving micro-mDice scores of 44.11 and 25.05, respectively.  These significant gains demonstrate that M\"obius enables SAM to accurately interpret text prompts and precisely segment both in-domain and unseen anatomies.
Fig.~\ref{fig:vis_vqa} \textbf{b} compares \textit{M}-SAM with IMIS-Net. Unlike IMIS-Net, which struggles with free-form prompts due to its BERT encoder and rigid templates, \textit{M}-SAM accurately interprets diverse instructions for precise segmentation. This is driven by M\"obius's bidirectional alignment, using \textit{M}-LVLM as a semantic checker to enforce mask-text consistency. Qualitative results across varied prompts, modalities, and anatomies further confirm \textit{M}-SAM's robust generalization and clinical adaptability.

\begin{figure*}
\centering
\includegraphics[width=\textwidth]{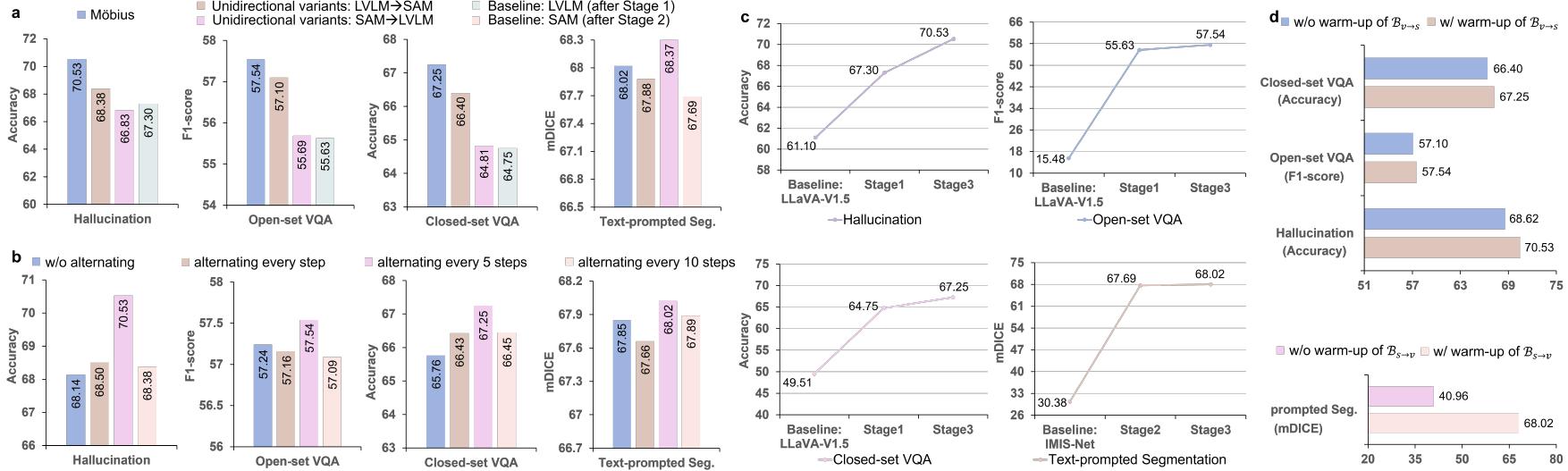}
\caption{\label{fig:ablation}
Ablation studies on the proposed training strategies and critical hyperparameters. 
\textbf{a} is the ablation on the disentanglement of the bidirectional mechanism of Möbius compared with baselines and unidirectional variants.
\textbf{b} is the ablation on the step size of the alternating training strategy. 
\textbf{c} is the performance progression across the multi-stage training. 
\textbf{d} is the ablation on the warm-up of two bridges. 
}
\end{figure*}

\subsection{Results on Object Hallucination} \label{sec:hallu}
We evaluate object-level hallucination on MedHOPE (Sec.~\ref{sec:medhope}) across four dimensions: modality, existence, location, and appearance. For generative tasks, we employ DeepSeek as an LLM-based evaluator to assess the accuracy of generated responses against the ground truth. As shown in Table~\ref{table:ObjectHallu}, \textit{M}-LVLM achieves excellent overall performance. Compared to peer-generation baselines (e.g., LLaVA-V1.5), \textit{M}-LVLM boosts the discriminative micro-average score from 61.10 to 70.53 and improves the generative score by 16.29. Furthermore, it achieves comparable performance against latest-generation models that are trained on massive datasets in the generative benchmark (e.g., 49.20 vs. 48.24 of HuatuoGPT-V). These gains validate M\"obius, which suppresses hallucination by tightly coupling text generation with region-aware visual grounding.
Despite these improvements, \textit{location} and \textit{appearance} remain challenging across all models. Our in-depth analysis reveals that mitigating these hallucinations requires complex anatomical spatial reasoning and fine-grained feature recognition beyond M\"obius's primary goal of object-level evidence grounding. For instance, determining spatial relationships requires comprehending global anatomical context rather than merely localizing the lesion. Since our work focuses on pixel-level lesion grounding via the \(B_{s \to v}\) bridge, it lacks explicit modeling of the global context and ultra-fine-grained cues. This motivates the explicit integration of global spatial modeling and fine-grained feature extraction into future medical LVLMs.

\subsection{Ablation Studies}\label{sec:ablation}

\subsubsection{Ablation on Disentanglement of the Bidirectional Mechanism}
To investigate the bidirectional mechanism, we compare Möbius with standalone baselines (LVLM and SAM from Stage 1 and 2) and two unidirectional variants. As shown in Fig.~\ref{fig:ablation} \textbf{a}, Möbius consistently outperforms the standalone baselines across all tasks. The unidirectional ablations highlight the complementary roles of the two interaction pathways. Retaining only LVLM$\rightarrow$SAM yields consistently lower performance than the full model, whereas retaining only SAM$\rightarrow$LVLM preserves stronger segmentation performance (68.37 mDice) but compromises language-related tasks. This contrast suggests that either direction alone is insufficient to achieve the same balance across tasks. By integrating both pathways, Möbius delivers stronger language-related performance while maintaining competitive segmentation performance. Overall, these results support the benefit of jointly modeling bidirectional supervision and compensation between LVLMs and SAMs.
Although the full bidirectional model achieves slightly lower segmentation than SAM$\rightarrow$LVLM, this marginal drop is accompanied by substantial gains across all VQA and hallucination tasks. Ultimately, integrating both pathways enables Möbius to achieve a more balanced and superior overall performance without substantially compromising segmentation quality, validating the necessity of joint bidirectional supervision and compensation.

\subsubsection{Ablation on the alternating training strategy}
As depicted in Fig.~\ref{fig:ablation} \textbf{b}, we conduct an ablation study to evaluate the impact of the alternation interval on our training strategy across four complex vision-language tasks. Comparing the non-alternating baseline against intervals of 1, 5, and 10 steps, we observe that an interval of 5 steps is optimal, consistently yielding the highest performance. While omitting the alternation or employing an overly infrequent interval ($10$ steps) constrains the synergistic benefits between tasks, excessively frequent alternation ($1$ step) introduces optimization instability and fails to yield improvements over the non-alternating baseline (e.g., text-prompted segmentation remains at $66.67$ and closed-set VQA drops to $66.43$). 
Notably, this performance variance offers empirical insights into the potential risk of error propagation in closed-loop systems. The degradation at the 1-step interval suggests that overly frequent updates might cause models to rapidly co-adapt to each other's transient errors, potentially leading to a vicious cycle of confirmation bias. In contrast, by strictly freezing the downstream model while updating the upstream one, our alternating strategy decouples their gradients to mitigate immediate error co-adaptation. The optimal 5-step interval provides sufficient stabilization time for the active model to consolidate robust representations before guiding the frozen model. Consequently, this intermediate alternation effectively mitigates the risk of error amplification, achieving a robust balance between maximizing cross-task synergy and maintaining optimization stability.

\subsubsection{Ablation on the Multi-Stage Training}
As shown in Fig.~\ref{fig:ablation} \textbf{c}, our multi-stage training progressively unifies LVLM and SAM for medical scenarios. The initial phases establish core clinical capabilities: Stage 1 (medical VQA fine-tuning of LLaVA-V1.5) boosts open-set VQA ($15.48$ to $55.63$), closed-set VQA ($49.51$ to $64.75$), and hallucination mitigation (F1-score: $61.10$ to $67.30$), effectively transferring general-domain models to medical applications. Meanwhile, Stage 2 (specializing IMIS-Net) remarkably enhances text-prompted segmentation (mDice: $30.38$ to $67.69$), which is crucial for precise object localization.
Then, Stage 3, the core of M\"obius, bridges these specialized modules to establish a closed-loop information flow, providing incremental refinement across all tasks (Fig.~\ref{fig:ablation} \textbf{a}). Notably, hallucination mitigation, which demands high clinical faithfulness and deep cross-modal reasoning, shows a further remarkable leap in Stage 3 (F1-score reaches $70.53$). This is attributed to the LVLM receiving supervision from SAM, enabling it to more accurately align generated responses with underlying visual objects. Consequently, open-set VQA, closed-set VQA, and text-prompted segmentation all reach their peak performance. These gains confirm that our bidirectional loop effectively mitigates modality bias and enables superior knowledge regularization between the previously independent systems. Overall, this progressive strategy successfully transfers general models to medical applications while maximizing factual consistency and segmentation accuracy through system bridging.

\subsubsection{Ablation on the warm-up of two bridges}
The results presented in Fig.~\ref{fig:ablation} \textbf{d} confirm the necessity of implementing a warm-up strategy during the training of two bridges that connect the LVLM and SAM systems. We observed consistent performance benefits across all evaluated medical tasks when the warm-up was applied. Notably, the complex text-prompted segmentation task exhibits a remarkable performance gain, improving drastically from $40.96$ to $68.02$. This massive improvement underscores the vital role of warm-up in stabilizing the optimization when integrating and co-optimizing two distinct pre-trained models. Furthermore, tasks requiring high clinical fidelity, such as hallucination mitigation, also show consistent improvements. These results demonstrate that the warm-up strategy is crucial to enable the bridging mechanism to effectively establish the desired closed-loop information flow and achieve its full potential in enhancing the framework's overall clinical reasoning and localization capabilities.

\begin{figure*}
\centering
\includegraphics[width=.95\textwidth]{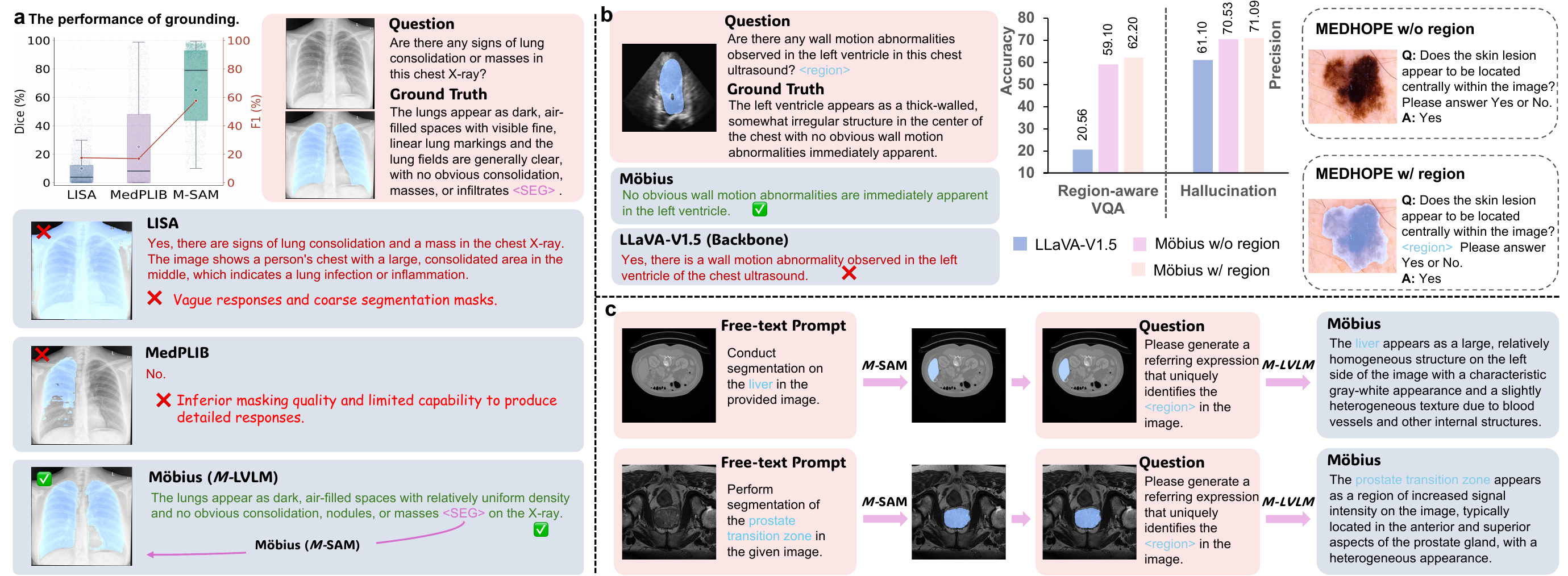}
\caption{\label{fig:additional_capability}{
Visualization of three advanced capabilities introduced by M\"obius, i.e., the visual grounding, region-aware VQA, and referring expression generation. \textbf{a} is the quantitative and qualitative results of our approach compared with SOTA visual grounding methods, where LISA and MedPLIB are specialized in general and medical domain respectively. \textbf{b} shows the precision and qualitative results of our \textit{M}-LVLM that w/ or w/o visual region as a prompt compared with backbone model on the region-aware VQA task and hallucination mitigation capability. \textbf{c} is the qualitative performance on referring expression generation task, where \textit{M}-LVLM serve as an assistance for real-time, object-level descriptions for SAM’s segmentation. }
}
\end{figure*}

\subsection{Advanced Capabilities Introduced by M\"obius} 
\label{sec:additional}
By integrating the two models, M\"obius unlocks mutual grounding between LVLM and SAM, thus expanding a suite of advanced capabilities that we detail in the following subsections. These capabilities substantially enhance the clinical utility of our framework, ultimately supporting more reliable deployment in real-world medical workflows.

\subsubsection{Visual grounding} This is a cutting-edge task that requires models to output the visual evidence along with the generation of text responses.
Benefiting from mutual compensation, our M\"obius framework naturally enables the visual grounding task, where \textit{M}-SAM works as an assistant to produce segmentation masks according to the generated critical objects followed by a \texttt{<SEG>} trigger token in the response. Fig.~\ref{fig:additional_capability} \textbf{a} shows that our method outperforms LISA~\cite{lai2024lisa} (general-domain) and MedPLIB~\cite{huang2025towards} (medical-domain) both quantitatively and qualitatively. As shown in the upper-left chart, our approach achieves substantially higher VQA accuracy and segmentation mDice scores than the other two SOTA visual grounding methods. Specifically, while LISA yields vague answers and anatomically implausible masks due to a lack of medical knowledge, and MedPLIB produces finer yet inaccurate segmentations with poor textual responses, our approach accurately segments target regions and generates clinically detailed answers. This demonstrates the effectiveness of unifying LVLM and SAM through mutual supervision.


\subsubsection{Region-aware VQA} It requires LVLMs to generate the answers conditioned on user-specified RoIs. 
In this work, to boost the free-text comprehension of SAM, we establish a cross-model optimization pathway that backpropagates supervision signals from \textit{M}-LVLM to \textit{M}-SAM, where the Region2Text Projector aligns the region-level visual features to the text embedding space of \textit{M}-LVLM, thereby equipping the \textit{M}-LVLM with the capability of region-aware VQA. 
The quantitative and qualitative results are depicted in Fig.~\ref{fig:additional_capability} \textbf{b} (left). 
Specifically, we observe that the backbone struggles with this task due to the absence of region-aware VQA training. In contrast, our model shows considerable improvements, a +41.64 increase in F1-score. 
Additionally, as shown in Fig.~\ref{fig:additional_capability} \textbf{b} (right), when providing the predefined RoI, the object-level hallucination mitigation performance on MedHOPE benchmark is also improved. Accordingly, by integrating region-aware VQA capability, our method significantly boosts the reliability of clinical LVLMs and SAMs.

\subsubsection{Referring expression generation} It requires models to generate a corresponding description about a particular RoI. 
Because of our framework bridging the information flow of \textit{M}-SAM$\rightarrow$\textit{M}-LVLM, our framework naturally supports this advanced capability, as shown in Fig.~\ref{fig:additional_capability} \textbf{c}. Specifically, given a complex free-text prompt that asks the model to segment a particular object, the \textit{M}-SAM firstly produces the mask that plots the region of concern. Then, the mask is delivered through the $\mathcal{B}_{s\rightarrow v}$ bridge to \textit{M}-LVLM. Finally, \textit{M}-LVLM generates the corresponding description for the masked region. Consequently, our M\"obius framework supports the free-text prompt segmentation and its referring expression generation in a continuous manner, which provides a clinically valuable application approach that enables real-time textual evidence-based verification of segmentation results, boosting the trustworthiness of the SAM model in clinical scenarios.

\section{CONCLUSION}
\label{sec:conclusion}
In this paper, we propose \textbf{M\"obius}, a bidirectional framework that enables mutual supervision between LVLM and SAM via alternating training, where each model provides task-specific supervision to the other through back-propagation. To support this design, we introduce \textbf{MedSegVQA}, the first large-scale dataset unifying object-level masks, labels, and region-aware Q\&A pairs, and \textbf{MedHOPE}, the first object-level hallucination benchmark probing modality, existence, location, and appearance. Experiments across 7 tasks validate that M\"obius enhances LVLM grounding and SAM language interaction, while demonstrating the utility of our dataset and benchmark.
Our work offers dual contributions: 
\textit{Technically}, it demonstrates bidirectional synergy between LVLMs and SAMs; 
\textit{Clinically}, it delivers traceable, cross-referenced evidence by jointly presenting reasoning and segmentation outputs, supporting trustworthy AI-assisted decision-making.

\textbf{Limitation.} 
First, expert validation reveals and removes ~4.68\% annotation errors in the MedSegVQA{-L} test set. Second, mitigating location and appearance hallucinations demands complex spatial reasoning and fine-grained feature recognition, which go beyond M\"obius' goal of pixel-level cross-modal and cross-model alignment. These limitations motivate future work on data cleaning and algorithm design.

\bibliographystyle{IEEEtran}
\bibliography{main}

\end{document}